\documentclass[11pt]{article}

\usepackage{acl}
\usepackage{times}
\usepackage{latexsym}
\usepackage[T1]{fontenc}
\usepackage[utf8]{inputenc}
\usepackage{microtype}
\usepackage{inconsolata}
\usepackage{graphicx}

\usepackage{tabularx}
\usepackage{booktabs}
\usepackage{multirow}
\usepackage{subcaption}
\usepackage{amsmath}
\usepackage{amssymb}

\title{On Tradies and Durries: Modelling Semantic Shift in New Zealand English Hypocoristics}

\author{
  \textbf{Sidney Wong}
\\
  Centre for Sustainability Research, University of Otago\\
  Te Pūnaha Matatini New Zealand's Centre of Research Excellence for Complex Systems\\
\\
  \small{
    \textbf{Correspondence:} \href{mailto:sidney.wong@otago.ac.nz}{sidney.wong@otago.ac.nz}
  }
}

\begin{document}
\maketitle
\begin{abstract}
    Speaker perception plays a major role in understanding language ideologies and the development of speech communities. However, amidst ongoing digital globalisation, speech communities of non-dominant varieties of English may perceive dominant varieties as a threat to their own linguistic vitality. Focusing on New Zealand English, this study uses hypocoristics as a salient lexical lens to examine whether everyday usage and semantic relations in online communities align with broader perceptions of regional persistence and change. Accordingly, the main contribution of this paper is showing how a salient lexical feature such as hypocoristics can be used to track regional lexical patterns and semantic shifts across georeferenced social media communities. Examining how these dialect-specific forms shift in meaning over time can also inform how researchers build corpora and language technologies for regional varieties.
\end{abstract}

\section{Background and Motivation}

    Speakers frequently form strong impressions about linguistic vitality \citep{preston_language_2010}, yet anecdotal observation cannot easily distinguish genuine linguistic change from passing noise or perception bias \citep{duhamelEndEgalitarianismSocial2015}. As one of three official languages in Aotearoa New Zealand (henceforth, New Zealand), English is spoken by approximately 95.4\% of the population \citep{stats_nz_place_2024}. Under the Three Circles of English model \citep{kachru_standards_1985}, national varieties are classified as Inner, Outer, or Expanding. With origins in the arrival and subsequent colonisation of New Zealand by British settlers in the 18\textsuperscript{th} and 19\textsuperscript{th} centuries \citep{gordon_new_2004}, New Zealand English (NZE) is an Inner Circle variety -- alongside American, Australian, British, Canadian, and Irish Englishes -- spoken in contexts where English is the primary language. Outer Circle Englishes serve as institutionalised second languages in former colonial territories, whereas Expanding Circle varieties are learned primarily as foreign languages.

    Even though NZE belongs to the Inner Circle, it remains a non-dominant variety in global social media and language technologies, where dominant varieties -- particularly American English -- are heavily over-represented in training data and tools \citep{zampieri_natural_2020}. Since the 1980s, concerns have persisted that distinct local usage may be eroded by increased globalisation, particularly with the popularisation of American pop culture in New Zealand \citep{meyerhoffLexicalShiftWorking1993}. Consequently, debates over cultural and linguistic Americanisation often touch on deeper questions of belonging and how regional identities are maintained online \citep{bayard_antipodean_1991}. The introduction of the English Language Act (2026) has called into question whether NZE is endangered and requires legislative protection as an official language \citep{wongEnglishDoesntNeed2026}.

    Evidence of Americanisation has often relied on frequentist approaches that track shifts in lexical variants associated with American English \citep{meyerhoffGlobalisationVernacularVariation2003}. This sociolinguistic framing can unnecessarily place surface linguistic forms on a binary spectrum, treating Americanisation as a straightforward replacement of local or British terms with American ones \citep{hundtNewZealandEnglish1998}. In practice, language variation and change are more complex, making morphosyntactic or morphosemantic phenomena a more informative gauge of underlying linguistic processes. Using social media as a segment of NZE's speech community, the primary contribution of this paper is to examine how salient morphosemantic features, such as hypocoristics, can be used to determine whether perceptions of globalisation are in line with actual language use.
    
\subsection{Sociolinguistic Variables}

    Structurally, lexical features remain one of the most distinctive aspects of NZE, despite the variety sharing 95\% of its lexical items with other Englishes \citep{deverson_handling_2000}. NZE lexis is also characterised by borrowing from te reo M\=aori -- the Indigenous language of New Zealand -- with roughly six out of every 1,000 words in speech derived from te reo M\=aori \citep{macalister_trends_1999}. In contrast to lexis, there are relatively few morphological or syntactic features specific to NZE \citep{bauer_grammatical_2007}. While morphosyntactic patterns tend to remain relatively stable and less susceptible to rapid change than open-class lexis, they are generally more frequent in running text than distinctive regional lexical items. Yet one of the most distinctive features of vernacular NZE is the productive use of hypocoristics \citep{bardsley_hypocoristics_2009,kiesling_english_2020}, which bridges morphological form and everyday lexical meaning rather than reducing variation to simple variant counts.

    As a morphosemantic feature shared with Australian English \citep{kiesling_english_2020}, hypocoristic forms of common nouns, personal names, and place names often appear in place of full-form equivalents in vernacular NZE speech and writing. Rather than relying on a single morphological mechanism, hypocoristic formation frequently combines clipping or truncation with vowel or diminutive suffixation -- as in \textit{tradie} from \textit{tradesman} -- and can involve other processes, such as metonymy paired with suffixation in \textit{sparky} for \textit{electrician} \citep{simpson_hypocoristics_2008, bardsley_hypocoristics_2009}. The four primary suffixes are -ie/-y (\textit{kindy} from \textit{kindergarten}), -o (\textit{arvo} from \textit{afternoon}), -er (\textit{tramper} from \textit{tramp}), and -s (\textit{turps} from \textit{turpentine}), though hypocoristics do not always follow a regular word-formation pattern (such as \textit{togs}, a clipping from \textit{toga} for \textit{swimming costume}).

\subsection{Computational Dialectology}

    To test whether such vernacular features are being eroded or maintained, computational linguistics and Natural Language Processing (NLP) provide systematic ways to evaluate public perceptions against large-scale community text while staying grounded in sociolinguistic context. Historically, corpus approaches to language variation and change focused on surface forms and distributional counts across lexis, morphology, and syntax. While computational methods such as text classifiers have been used in computational dialectology, these `bag-of-words' approaches often rely on overt cues such as place names and therefore offer limited insight into underlying semantic variation and change over time (\citealp{eisenstein_latent_2010}; \citealp{dunn_stability_2022}).

    The introduction of embedding models such as Word2Vec \citep{mikolov_efficient_2013} has made it possible to trace diachronic semantic change by comparing shifts in vector spaces across varieties and time periods. This line of research began with early work on historical corpora by \citet{kim_temporal_2014}, who used vector semantics to quantify semantic differences via geometric distance. \citet{hamiltonDiachronicWordEmbeddings2016} further expanded on this work by analysing semantic change in \textit{gay}, \textit{broadcast}, and \textit{awful} within the Google Books corpus, inferring change over time from shifts in geometric distance. Whether such shifts in geometric distance are meaningful depends on the quality and representativeness of the training corpus.
    
    While these studies yield meaningful insights at a globalised level, they raise questions about the validity of such approaches for non-dominant varieties like NZE. Large corpora such as Google Books have notable limitations when studying contemporary social and cultural shifts across registers \citep{pechenick_characterizing_2015}. More specifically, forms of geographic bias such as production bias -- where the overwhelming majority of digitised texts originate from dominant publishing centres like the United States and the United Kingdom -- skew the representation of regional usage \citep{biberRepresentativenessCorpusDesign1993}. Gaps in source metadata further complicate claims about how corpus shifts reflect real-world linguistic change rather than sampling or composition artefacts \citep{koplenig_impact_2017}, underscoring the need for both corpora and methodologies grounded in specific speech communities.
    
    Transformer-based language models, such as BERT \citep{devlin_bert_2019}, have also revolutionised lexical semantic shift detection (\citealp{cassotti_xl-lexeme_2023}; \citealp{montanelli_survey_2024}). Much like the Google Books corpus, however, these models rely on pre-training data in which non-dominant varieties are heavily under-represented, risking the imposition of dominant-variety semantic priors onto local usage. Moreover, because transformer models distribute contextual representations across multiple hidden layers, isolating stable, type-level semantic shifts requires complex aggregation choices that can obscure linguistic interpretability. By contrast, static embedding models trained directly on smaller, community-specific corpora remain computationally tractable, avoid external training biases, and yield transparent vector spaces that capture meaningful regional semantic patterns \citep{stringham_evaluating_2020}.
    
    In debates surrounding globalisation and dialect diversity -- including recurring public anxieties that American English is eroding local varieties -- researchers need empirical ways to examine whether distinct regional forms persist in day-to-day usage \citep{joshi_natural_2025}. Recent advances in NLP have made it possible to examine semantic structure and shifts in meaning beyond raw variant frequencies. Because hypocoristics are widespread and familiar in everyday usage \citep{bardsley_hypocoristics_2009}, tracking their semantic relationships over time allows us to move past frequentist approaches and test claims about regional persistence and change \citep{hundtNewZealandEnglish1998}.
    
\section{Methodology}

    \begin{table*}
        \footnotesize
        \centering
        \renewcommand{\arraystretch}{1.4}
        \setlength{\tabcolsep}{10pt}
        \begin{tabularx}{\textwidth}{>{\raggedright\arraybackslash}p{3.2cm} >{\raggedright\arraybackslash}X}
            \toprule
            Suffix & List of Hypocoristics \\
            \midrule
            -ie / -y ($n=26$) & brownie (\textit{slice}), chippy (\textit{potato\_chip}), cocky (\textit{cockatoo}), cuzzy (\textit{cousin}), durrie (\textit{cigarette}), fizzy (\textit{soda}), greenie (\textit{environmentalist}), kindy (\textit{kindergarten}), lippy (\textit{lipstick}), mozzie (\textit{mosquito}), nappy (\textit{diaper}), pokie (\textit{poker}), pommy (\textit{brit}), scarfie (\textit{university\_otago}), scratchie (\textit{lotto}), sharpie (\textit{bird}), sparky (\textit{electrician}), stubbie (\textit{beer}), tinnie (\textit{marijuana}), townie (\textit{city}), trackie (\textit{pants}), tradie (\textit{tradesman}), truckie (\textit{driver}), vollie (\textit{volunteer}), welly (\textit{wellington}), westie (\textit{auckland}) \\
            \midrule
            -o ($n=10$) & aggro (\textit{angry}), agro (\textit{angry}), arvo (\textit{afternoon}), bizzo (\textit{business}), hospo (\textit{hospitality}), kiddo (\textit{child}), rego (\textit{registration}), righto (\textit{okay}), servo (\textit{petrol\_station}), smoko (\textit{break}) \\
            \midrule
            -er ($n=19$) & banger (\textit{sausage}), bludger (\textit{unemployed}), bottler (\textit{good}), cobbler (\textit{sheep}), damper (\textit{bread}), dunger (\textit{car}), flatter (\textit{roommate}), joker (\textit{man}), offsider (\textit{rugby}), packer (\textit{insulation}), rager (\textit{party}), rigger (\textit{beer}), slipper (\textit{spank}), sneaker (\textit{shoes}), snapper (\textit{fish}), spinner (\textit{coin}), swagger (\textit{traveller}), tramper (\textit{hiker}), trundler (\textit{trolley}) \\
            \midrule
            -s ($n=4$) & maccas (\textit{mcdonalds}), togs (\textit{swimming}), turps (\textit{paint}), wellies (\textit{gumboot}) \\
            \bottomrule
        \end{tabularx}
    
        \caption{Hypocoristic Word-Pairs for Evaluation. The list of 59 hypocoristic word pairs which we use to evaluate the Word2Vec embedding models. We have excluded hypocoristics which were out of vocabulary. Where the full-form equivalent was out of vocabulary, we have applied one of the two strategies (concept-related or word synonyms) to provide a suitable comparison.}
        \label{tab:hypo_wordpairs}
    \end{table*}

    Since the introduction of the internet in the 20\textsuperscript{th} century, social media has been viewed as a valuable source for linguists to examine language variation and change \citep{nguyen_dialect_2021}. Computational approaches have increasingly drawn on georeferenced social media to study how language patterns map onto populations \citep{johnson_geography_2016}. We examine NZE hypocoristics across Reddit communities carried out across two stages: diatopic variation and diachronic change. Our initial focus is diatopic variation, also known as geographic variation. We then move our focus to diachronic change, also known as change over time.

\subsection{Data Source}
\label{subsec:data_source}

    Our social media language data comes from Reddit through the Pushshift API \citep{baumgartner_pushshift_2020}. Reddit communities, or \textit{subreddits}, are often organised around a specific topic \citep{panek_understanding_2022}. We are primarily interested in the place-based communities on Reddit often associated with countries, regions, or cities. These place-based communities provide implicit geographic information as a form of geo-referenced language data. We have presented the corpus characteristics for the country-level communities in Table \ref{tab:reddit_communities} in Appendix \ref{app:corpus_dimensions-country} and for New Zealand-related communities in Table \ref{tab:nz_communities} in Appendix \ref{app:corpus_dimensions-nz}.

\subsection{Feature Selection}
\label{subsec:feature_selection}

    \citet{bardsley_hypocoristics_2009} noted over 1,150 instances documented for NZE alone. However, not all hypocoristics remain in contemporary usage. Therefore, we used Wiktionary as a contemporary source of dialect information \citep{meyer_wiktionary_2012, wongWiktionaryCrowdsourcedLexicon2026}. To determine which hypocoristics from NZE were in current usage, we cross-referenced the Wiktionary entries by examining their token frequencies in the comments of \texttt{r/newzealand}. Of the 148 entries, 39.9\% ($n=59$) appeared in the corpus. We have presented the token frequencies of these hypocoristics in Table \ref{tab:hypocoristic_counts} in Appendix \ref{app:features} for six Inner-Circle Englishes.
    
\subsection{Model Architecture}
\label{subsec:model_architecture}
    
    In light of the limitations of more advanced transformer-based embedding models \citep{stringham_evaluating_2020}, static word embeddings therefore remain a practical, interpretable choice for testing claims about regional persistence and semantic shift in non-dominant varieties, motivating our use of community-specific Word2Vec models to examine diatopic and diachronic variation in NZE. We trained embedding models using the two prevailing Word2Vec architectures: continuous bag-of-words (\texttt{CBOW}) and skip-gram with negative sampling (\texttt{SGNS}). The \texttt{CBOW} model predicts a target word based on neighbouring words, whereas the \texttt{SGNS} model predicts surrounding context words based on a target word. In practical terms, the \texttt{CBOW} model is faster to train on large datasets than \texttt{SGNS}, which is more computationally expensive. 

\subsection{Stage 1: Diatopic Variation}
\label{sec:phase1}

    To compare diatopic variation across geographic dialects of English, we draw on the Three Circles of English model to establish a corpus of Reddit communities associated with New Zealand-related, Inner Circle and Outer Circle varieties of English \citep{kachru_standards_1985}.

\subsubsection{Training Corpus}
\label{subsec:training_corpus}

    \begin{table}
      \footnotesize
      \centering
      \begin{tabularx}{\linewidth}{l >{\raggedright\arraybackslash}X}
        \toprule
        Candidate & Communities \\
        \midrule
        \texttt{NewZealand} & \texttt{r/auckland}, \texttt{r/thetron}, \texttt{r/Tauranga}, \texttt{r/Wellington}, \texttt{r/chch}, \texttt{r/dunedin} \\
        \texttt{InnerCircle} & \texttt{r/canada}, \texttt{r/usa}, \texttt{r/ireland}, \texttt{r/unitedkingdom}, \texttt{r/australia}, \texttt{r/newzealand} \\
        \texttt{OuterCircle} & \texttt{r/Kenya}, \texttt{r/southafrica}, \texttt{r/india}, \texttt{r/pakistan}, \texttt{r/malaysia}, \texttt{r/Philippines} \\
        \texttt{Google300} & \\
        \bottomrule
      \end{tabularx}
      \caption{The Reddit communities (subreddits) included as part of the training corpus for each candidate model.}
      \label{tab:training_corpus}
    \end{table}

    We restricted the text-types to the submission selfpost body texts and the comments. The corpus dimensions of country-level communities are presented in Table \ref{tab:reddit_communities} of Appendix \ref{app:corpus_dimensions-country}. We train three candidate models using the inner-circle country-level communities (\texttt{InnerCircle}), and the outer-circle country-level communities (\texttt{OuterCircle}), and the New Zealand city-level communities (\texttt{NewZealand}). Including the baseline \texttt{Google300} model \citep{mikolov_efficient_2013}, we have four candidate models that represent four different admixtures of English varieties.

\subsubsection{Feature Engineering}
\label{subsec:feature_engineering1}

\begin{table*}
        \footnotesize
        \centering
            
            \begin{tabularx}{\textwidth}{ll*{6}{>{\centering\arraybackslash}X}c}
                \toprule
                \multirow{2}{*}{Source} & \multirow{2}{*}{Target} & \multicolumn{2}{c}{NewZealand} & \multicolumn{2}{c}{InnerCircle} & \multicolumn{2}{c}{OuterCircle} & \multirow{2}{*}{Google300} \\
                & & \texttt{CBOW} & \texttt{SGNS} & \texttt{CBOW} & \texttt{SGNS} & \texttt{CBOW} & \texttt{SGNS} & \\
                \midrule
                \addlinespace[1em]
                bach & crib & 0.359 & \textbf{0.444} & 0.232 & 0.306 & 0.213 & 0.327 & 0.107 \\
                banger & sausage & 0.480 & 0.401 & \textbf{0.497} & 0.425 & 0.384 & 0.473 & 0.211 \\
                beehive & government & 0.171 & 0.369 & 0.012 & 0.362 & -0.095 & \textbf{0.397} & 0.056 \\
                bog & toilet & 0.246 & 0.278 & \textbf{0.312} & 0.226 & 0.061 & 0.255 & 0.179 \\
                dairy & superette & 0.515 & \textbf{0.516} & - & - & - & - & 0.256 \\
                fizzy & soda & \textbf{0.834} & 0.821 & 0.688 & 0.648 & 0.474 & 0.650 & 0.432 \\
                raro & cordial & 0.628 & \textbf{0.638} & 0.413 & 0.496 & - & - & - \\
                snag & sausage & 0.450 & 0.332 & \textbf{0.598} & 0.463 & 0.194 & 0.193 & 0.063 \\
                tramp & hike & \textbf{0.647} & 0.556 & 0.475 & 0.453 & 0.158 & 0.360 & 0.150 \\
                yarn & conversation & 0.334 & \textbf{0.387} & 0.117 & 0.358 & -0.099 & 0.133 & 0.086 \\
                \addlinespace[1em]
                \bottomrule
            \end{tabularx}

        \caption{Cosine similarity measures between ambiguous words in NZE (Source) and their equivalent synonyms (Target). The columns include the mean cosine similarity for the continuous bag-of-words (CBOW) architecture and the skip-gram with negative sampling (SGNS) architecture. The measures are grouped by the four candidate Word2Vec embedding models including the New Zealand city-level communities (\texttt{NewZealand}), the inner-circle communities (\texttt{InnerCircle}), the outer-circle communities (\texttt{OuterCircle}), and the \texttt{Google300} open-source model \cite{mikolov_efficient_2013}.}
        \label{tab:ambiguous_words}
        
    \end{table*}

    Because each country-level community differs in size, we drew a sample of observations and split any observation longer than 500 words into 500-word chunks. The final training datasets for the Inner Circle and Outer Circle country-level communities each contain 500 million words. By contrast, the baseline \texttt{Google300} model was trained on 1.6 billion words. We then applied additional data-cleaning procedures: first, we removed all observations posted by moderators and any author whose name contained `spam' or `bot' to minimise machine-generated text; second, we removed non-Latin script characters (except diacritics), URLs, and strings beginning with `u/' or `r/'. To reduce the influence of named entities such as place names, we ran named entity recognition with \texttt{spaCy} and added 161,796 New Zealand-specific place names to the \texttt{spaCy} recogniser pipeline for the New Zealand city-level communities only. 

\subsubsection{Model Hyperparameters}
\label{subsec:model_development1}

    We train a suite of static Word2Vec embedding models using both the \texttt{CBOW} and \texttt{SGNS} architectures. In total, we have six candidate models including \texttt{Google300} as the baseline model. We set the embedding dimensionality to 300 and the context window size to 5, and used a minimum word frequency threshold of 5 to filter out rare tokens.

\subsubsection{Evaluation}
\label{subsec:evaluation1}

    For Stage 1, we expect cosine similarity across the NZE hypocoristic word pairs and ambiguous lexical pairs to be highest in the \texttt{NewZealand} model, which is trained directly on local New Zealand city-level Reddit communities. In vector space models of lexical semantics, cosine similarity quantifies the directional alignment between two embedding vectors independent of their vector norms. Because these hypocoristics and regional senses are most salient in everyday New Zealand usage, we predict alignment from \texttt{NewZealand} to the broader \texttt{InnerCircle} and \texttt{OuterCircle} corpora, with the general-purpose \texttt{Google300} baseline showing the lowest alignment and highest out-of-vocabulary rates. We also expect \texttt{SGNS} to capture specific regional associations more effectively than \texttt{CBOW}, particularly for lower-frequency or specialised dialect forms.
    
\subsection{Stage 2: Diachronic Change}
\label{sec:phase2}

    Once diatopic variation is established, we explore diachronic change. Across the hypocoristic pairs, we may observe semantic divergence or convergence over time. We are also interested in whether diachronic change is detectable not only across hypocoristic word pairs, but at a corpus level -- that is, whether the dialect signature of NZE is increasing or decreasing within New Zealand-related Reddit communities. For this stage, we focus solely on New Zealand-related communities on Reddit.
    
\subsubsection{Expanded Training Corpus}
\label{subsec:feature_engineering2}

    To explore diachronic change, we split the corpus temporally and examine how cosine similarity measures shift over time \citep{kutuzov_diachronic_2018}. To expand our corpus, we use a passive data collection approach by manually coding self-posts and comments from \texttt{r/NZMetaHub} to establish a network of New Zealand-related communities \citep{rocha-silva_passive_2024}. The New Zealand-related Reddit communities selected through this approach are listed in Table \ref{tab:nz_communities}. One advantage of this approach is that it captures both domain-specific and more general language use \citep{roberts_assessing_2016}. During data collection, we identified over 261 communities promoted as relevant to New Zealand, of which 69 ($n=26.4\%$) were inactive or had been deleted. Of the 261 communities, we located 32 in the Pushshift dumps \citep{baumgartner_pushshift_2020} in addition to \texttt{r/newzealand}. Combining these 33 New Zealand-related communities yields a corpus of 4.26 billion words, comprising 2.51 billion from \texttt{r/newzealand}, 706 million from the New Zealand city-level communities, and 1.01 billion from the remaining communities.

\subsubsection{Sampling and Feature Engineering}
\label{subsec:sampling}

    To create time-series training data with an equal number of samples per period, we split the corpus into quartiles using a proportional sampling strategy. The four periods are before October 2019, November 2019 to January 2022, February 2022 to August 2023, and after September 2023, with 187 million words per period. Each 187-million-word slice consists of 69.7\% from \texttt{r/newzealand}, 20.8\% from other communities, and the remaining 9.5\% from city-level communities. We applied the same data-cleaning procedures to the expanded corpus as we did for the New Zealand city-level communities, and retained the feature engineering steps from Stage 1. After filtering observations of 500 words or longer, we obtain a dataset of approximately 1.35 billion words, consisting of 832 million words from \texttt{r/newzealand}, 182 million words from city-level communities, and 339 million words from other communities.

\subsubsection{Model Development}
\label{subsec:model_development}

    We employ sequential and incremental training strategies when developing our diachronic static embedding models. Under sequential training, a separate embedding model is trained independently on each time period's data slice, keeping the vocabulary size relatively stable across periods. By contrast, incremental training updates a single model continuously across successive time periods, expanding the vocabulary and allowing vector representations to adapt cumulatively as new data is introduced. For hyperparameters, we set the embedding dimensionality to 300 and the context window size to 5, and used a minimum word frequency of 5 to remove low-frequency tokens.

\subsubsection{Evaluation}
\label{subsec:evaluation2}

    For Stage 2, we expect diachronic models trained on New Zealand-related Reddit communities to capture gradual shifts in semantic alignment over time as community discourse evolves and new senses emerge. Under sequential training, we expect mean cosine similarity and vocabulary size to remain relatively stable across time periods because each slice is estimated independently, whereas incremental training should exhibit cumulative vocabulary growth and greater shifts in similarity as earlier representations are updated with newer data. At the lexical level, we expect polysemous hypocoristics such as \textit{snapper} and \textit{chippy} to show trajectories aligned with real-world events and shifting salience across senses rather than arbitrary drift.

\subsection{Code and Data Availability}
\label{subsec:code_data}

    The code, training data, and static embedding models will be made available in public repositories following peer review.

\section{Results}
\label{subsec:results1}
    
    We first compared cosine similarity across the candidate embedding models on ten NZE words that are semantically ambiguous in other varieties of English, with the word pairs listed in Table \ref{tab:ambiguous_words}. Because these pairs are conceptually related in NZE, their vectors should be closer together -- yielding higher cosine similarity -- in a NZE-specific embedding model. Conversely, where that relationship is absent from the training data, similarity should be lower (corresponding to greater geometric distance).

\subsection{Diatopic Variation}

        \begin{table}
        \footnotesize
        \centering
            
            \begin{tabularx}{\linewidth}{l*{3}{>{\centering\arraybackslash}X}c}
                \toprule
                Model & CBOW & SGNS & OOV & Vocab. \\
                \midrule
                \addlinespace[1em]
                \texttt{NewZealand} & 0.406 & 0.512 & - & 61K \\
                \texttt{InnerCircle} & 0.391 & 0.471 & 8 & 103K\\
                \texttt{OuterCircle} & 0.294 & 0.445 & 36 & 155K \\
                \texttt{Google300} & - & 0.325 & 10 & 3M \\
                \addlinespace[1em]
                \bottomrule
            \end{tabularx}

            \caption{Evaluation of the four candidate Word2Vec embedding models. The columns show the mean cosine similarity for the continuous bag-of-words (\texttt{CBOW}) and skip-gram with negative sampling (\texttt{SGNS}) architectures, along with the number of out-of-vocabulary tokens (OOV) and vocabulary size (Vocab.).}
            \label{tab:diatopic_metrics}
        
    \end{table}
    
    We now present the performance metrics for the candidate Word2Vec embedding models in Table \ref{tab:diatopic_metrics}. Across the 59 hypocoristic word pairs, mean cosine similarity using the \texttt{SGNS} architecture was higher across the board than with \texttt{CBOW}. As expected, the model trained on New Zealand city-level communities (\texttt{NewZealand}) with \texttt{SGNS} achieved the highest mean cosine similarity at 0.512, followed by the Inner Circle (\texttt{InnerCircle}) and Outer Circle (\texttt{OuterCircle}) country-level models, and lastly the baseline \texttt{Google300}. Aside from \texttt{Google300}, the \texttt{OuterCircle} model trained with \texttt{SGNS} also achieved a higher mean cosine similarity than the \texttt{NewZealand} model trained with \texttt{CBOW}.
    
\subsection{Diachronic Change (4-Periods)}

    \begin{table}
            
            \footnotesize
            \centering
                \begin{tabularx}{\linewidth}{*{4}{>{\centering\arraybackslash}X} 
                *{3}{>{\centering\arraybackslash}X}}
                    \toprule
                    \multirow{2}{*}{Period} & \multicolumn{2}{c}{Sequential} & \multicolumn{2}{c}{Incremental}\\
                    & Cosine & Vocab. & Cosine & Vocab. \\
                    \midrule
                    \addlinespace[1em]
                    P1 & 0.515 & 61,924 & 0.515 & 61,924 \\
                    P2 & 0.529 & 58,187 & 0.495 & 79,327 \\
                    P3 & 0.533 & 58,389 & 0.480 & 91,498 \\
                    P4 & 0.527 & 57,956 & 0.461 & 101,458 \\
                    \addlinespace[1em]
                    \bottomrule
                \end{tabularx}

        \caption{Comparison of sequential and incremental Word2Vec embedding models: the period label (Period), the mean cosine similarity for the 59 hypocoristic word pairs from Wiktionary (Cosine), and the total number of words and phrases in the vocabulary (Vocab.) grouped by training procedure (separate periods for Sequential vs. cumulative periods for Incremental).}
        \label{tab:cosine-embedding}
        
    \end{table}

    \begin{figure*}
      \centering
    
      \includegraphics[width=\linewidth]{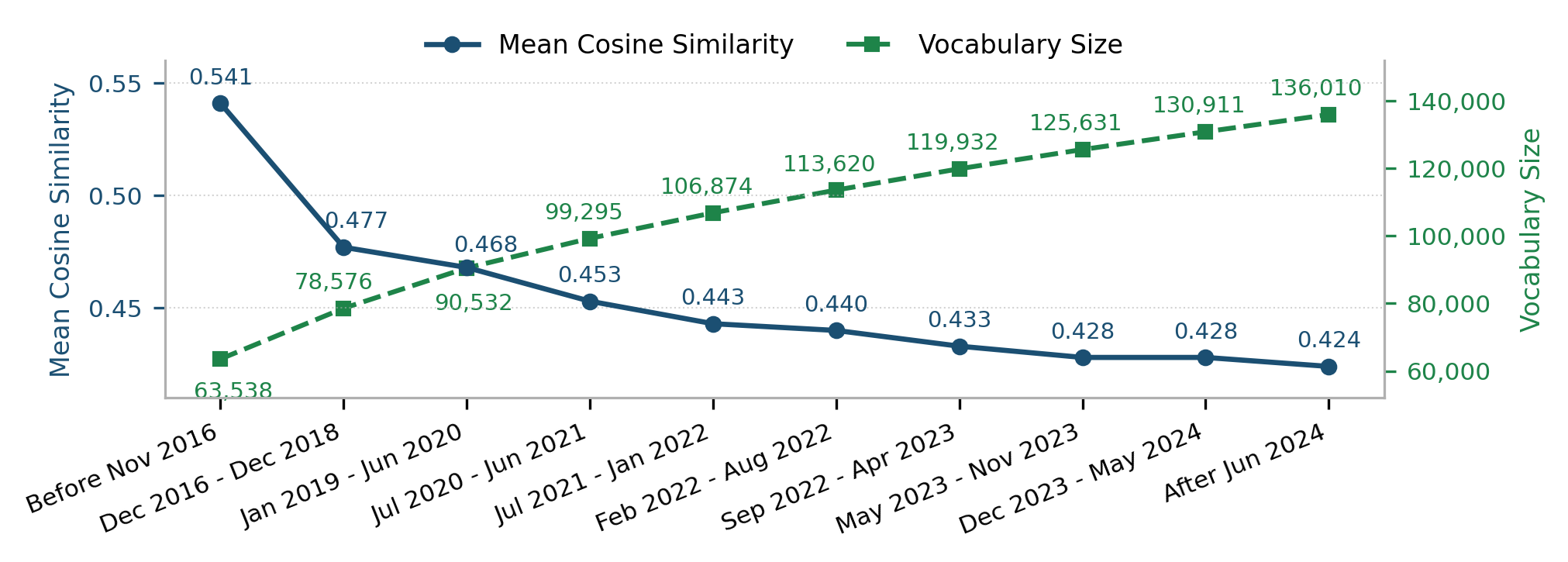}
      \caption{Performance metrics for diachronic Word2Vec models across ten periods, showing mean cosine similarity for the 59 Wiktionary hypocoristic word pairs and vocabulary size over time.}
      \label{fig_cosine}
      
    \end{figure*}

    Based on the 59 hypocoristic word pairs, the strongest Word2Vec model in Stage 1 was trained on data from the New Zealand city-level communities using the \texttt{SGNS} architecture. We now present the performance metrics for sequential and incremental diachronic models in Table \ref{tab:cosine-embedding}. In the sequential models, mean cosine similarity across the evaluation set remained stable over the four periods (varying by 0.018), and vocabulary size stayed relatively steady between 57,956 and 61,924 words and phrases. The incremental models, by contrast, showed a steady decline in mean cosine similarity from 0.515 to 0.461 across the four periods, suggesting an increasing semantic distance between the hypocoristic and full-form/target forms as the vocabulary expanded.

\subsection{Diachronic Change (10-Periods)}

    Evaluating diachronic change across only four time periods offers a coarse view of semantic shifts. To increase the number of training periods, we lowered the minimum observation length from 500 words to 150 words, a threshold chosen based on mean sample lengths (198 words for \texttt{r/newzealand}, 162 words for the city-level communities, and 162 words for the other communities). This increased the training data by 86.6\% to 2.52 billion words, including 1.5 billion words from \texttt{r/newzealand}, 394 million words from the city-level communities, and 603 million words from other communities. Using the same sampling strategy, we split the New Zealand-related corpus into ten periods of 161 million words each. Although this represents a 13.7\% reduction in words per period compared with the quartiles, it provides 2.5 times as many time periods for a more granular view of diachronic change. Across the ten periods (see Figure \ref{fig_cosine}), we observed a gradual decrease in cosine similarity over time, suggesting that semantic distance across the hypocoristic word pairs as a group has increased.

\section{Discussion}
\label{sec:discussion}

    In line with our expectations for Stage 1, semantic alignment across the NZE hypocoristic pairs and locally ambiguous terms was highest in the \texttt{NewZealand} model trained on city-level Reddit communities, showing a clear gradient relative to the broader \texttt{InnerCircle} and \texttt{OuterCircle} corpora and the \texttt{Google300} baseline. This pattern indicates that community-specific discourse captures regional lexical associations more strongly than general-purpose or broad cross-variety corpora. \texttt{SGNS} consistently outperformed \texttt{CBOW} across the evaluated pairs, suggesting that skip-gram with negative sampling is better suited to capturing specialised or lower-frequency dialectal relationships in social media data.

    For Stage 2, the diachronic models trained on New Zealand-related Reddit communities captured measurable shifts in semantic alignment over time as community discourse and vocabulary evolved. Under sequential training, mean cosine similarity and vocabulary size remained relatively stable across periods because each slice was estimated independently, whereas incremental training exhibited steady vocabulary growth and a decline in mean cosine similarity as earlier representations were updated with newer data. Changes in similarity between source and target words may also be influenced by vocabulary growth, which more than doubled from the initial period ($n=63,538$) to the final period ($n=136,010$). 
    
    To illustrate how the diachronic embedding models capture semantic shift in practice, we examined two high-frequency hypocoristics in the New Zealand-related corpus: \textit{snapper} and \textit{chippy}. Their similarity scores are reported in Table \ref{tab:snapper_chippy} and visualised in Figure \ref{fig:hypocoristics_tsne}.

    \begin{table}
        \footnotesize
        \centering
        
            \begin{tabularx}{\linewidth}{ll*{3}{>{\centering\arraybackslash}X}}
            \toprule 
            Source & Target & Start & End & $\Delta$ \\ 
            \midrule
            \addlinespace[1em]
            \multirow[c]{2}{*}{snapper}
            & \underline{fish} & 0.388 & 0.429 & 0.041 \\
            & card & 0.418 & 0.341 & -0.077 \\
            \addlinespace[1em]
            \multirow[c]{2}{*}{chippy}
            & \underline{potato\_chip} & 0.821 & 0.24 & -0.581 \\
            & prime\_minister & 0.196 & 0.367 & 0.171 \\
            \addlinespace[1em]   
            \bottomrule
            \end{tabularx}

            \caption{Diachronic cosine similarity of \textit{snapper} and \textit{chippy}: source term (\texttt{Source}), conservative and innovative target words (\texttt{Target}), cosine similarity in Period 1 (\texttt{Start}) and Period 10 (\texttt{End}), and change over time ($\Delta$).}
            \label{tab:snapper_chippy}
        
    \end{table}

    \paragraph{\textit{snapper}} ($n=6,980$). The conservative sense refers to the fish species, whereas the innovative sense refers to the contactless electronic transit card launched in Wellington in 2008. We observed a decrease in similarity with the innovative target (\textit{card}) over time alongside an increase with the conservative target (\textit{fish}). After its launch in Wellington, the card was temporarily introduced in Auckland (2011) and Whangārei (2014) before being withdrawn from both cities between 2013 and 2018, remaining primarily a Wellington regional system as of June 2025.
    
    \paragraph{\textit{chippy}} ($n=3,496$). Across the New Zealand-related communities, \textit{chippy} is more frequent than \textit{chippie} (989 tokens) and the plural \textit{chippies} (804 tokens), and outnumbers the explicit form \textit{potato chip} (141 tokens), though its plural \textit{potato chips} appears 2,872 times (alongside 18,406 tokens of \textit{chip} and 35,202 of \textit{chips}). \textit{Chippy} also overlaps with a nickname associated with former New Zealand Prime Minister Chris Hipkins. In Table \ref{tab:snapper_chippy}, similarity with \textit{potato\_chip} decreased from Period 1 to Period 10 while similarity with \textit{prime\_minister} increased.

    \subsection{Key Findings}
    
    Using the hypocoristic word pairs, we were able to distinguish the New Zealand city-level communities (\texttt{NewZealand}) from the other community cohorts and the baseline model. Most notably, the \texttt{NewZealand} embedding model was the most sensitive to the semantic relationships among the 59 hypocoristic word pairs based on mean cosine similarity, whereas \texttt{InnerCircle}, \texttt{OuterCircle}, and \texttt{Google300} showed markedly lower sensitivity. This suggests that morphosemantic features such as NZE hypocoristics can help assess dialectal alignment across corpora.
    
    \paragraph{Real-World Diachronic Changes}
    
    At the lexical level, the trajectories of polysemous hypocoristics such as \textit{snapper} and \textit{chippy} align with real-world developments and shifts in sense salience rather than arbitrary drift or simple lexical replacement. This demonstrates that static embeddings paired with targeted community data can capture meaningful sociolinguistic change. We have visualised the change over time in Figure \ref{fig:hypocoristics_tsne} in Appendix \ref{app:semantic_shift}.
    
    \paragraph{Static Embedding Models}
    
    Although semantic extension can produce polysemy, both case studies indicate that the shifts observed in the expanded corpus reflect real-world events rather than mere artefacts of static embedding models. Overall, the semantic patterns across the New Zealand-related Reddit communities align broadly with established NZE usage. To illustrate the performance of transformer-based embedding models, we have included the cosine similarity measures for semantically ambiguous word pairs (as shown in Table \ref{tab:ambiguous_words}) for popular open-source models in Table \ref{tab:model_scores} in Appendix \ref{app:llm}.
    
    \paragraph{Low- and Under-resourced Contexts}
    
    Expanding the corpus and increasing the number of time periods enable finer-grained tracking, while lowering the observation length threshold from 500 to 150 words did not appear to degrade evaluation performance. Drawing on \texttt{r/NZMetaHub} also helped capture communities with broader New Zealand interests beyond city-specific subreddits, providing a more representative basis for testing claims about regional language use. This further supports the use of static embedding models in analysing diatopic variation and diachronic change in low- or under-resourced contexts.
    
    \section{Conclusion}
    \label{sec:conclusion}
    
    In examining NZE hypocoristics across Reddit communities, we illustrate how a culturally salient morphosemantic feature can empirically test broader perceptions of globalisation and dialect vitality. Rather than treating language variation and change as a discrete binary process \citep{meyerhoffGlobalisationVernacularVariation2003}, we paired cross-community comparisons with diachronic semantic modelling. In fact, the results suggest that digital speech communities continue to negotiate regional identity even in online spaces that transcend traditional geographic boundaries. Temporally-bound examples like \textit{snapper} and \textit{chippy} reveal how regional forms persist in the face of globalisation. Amidst broader cultural and digital polarisation, grounding computational analysis in relevant sociocultural context offers a way to frame variation and change as a dynamic process. These methods may help us better understand linguistic diversity and vitality while supporting resource development for low- and under-resourced language communities.

\section*{Ethical Considerations}

    Any discussions around language perception, linguistic vitality, or identity can easily become contentious, especially when computational findings intersect with public debates over cultural influence or local authenticity. In this study of NZE hypocoristics across online communities, we have examined only a segment of the broader speech community; while focusing on NZE helps counter the over-representation of dominant varieties in NLP, we must be careful not to conflate general NZE Reddit usage with all speech communities in New Zealand. This is particularly important within the context of New Zealand as the product of settler-colonialism. Using social media data also raises important ethical considerations regarding user privacy, terms of use, and data availability. Even when Reddit posts and comments are publicly accessible through archives such as Pushshift, users generally do not expect their everyday posts to be compiled into linguistic datasets or used for dialectal profiling, nor should georeferenced or community-inferred models be repurposed to infer users' locations, backgrounds, or identities without consent. Furthermore, drawing on historical Pushshift dumps and public Reddit data introduces practical and ethical obligations around deleted posts, user removal requests, and platform terms of service, calling for caution when releasing code, datasets, and trained models following peer review.

\section*{Limitations}

    Corpus approaches may unintentionally introduce methodological constraints. Because Reddit's user base skews younger, more technologically literate, and demographically distinct from the wider New Zealand population, treating participation in place-based or New Zealand-related subreddits (such as r/newzealand, city subreddits, or communities identified via r/NZMetaHub) as a proxy for New Zealand English speakers introduces demographic noise, as contributors may include visitors (non-local bias). In terms of modelling choices, the reported cosine similarity trajectories and point differences are descriptive rather than inferential. These modelling and metric choices also shape how semantic shifts are interpreted. Because static Word2Vec models assign a single vector to each surface word form, distinct senses of polysemous terms and context-dependent shifts are conflated, and in incremental or multi-period setups where vocabulary size more than doubles (from 63,538 to 136,010 across the ten periods), changes in cosine similarity may reflect shifts in vector-space density and token frequencies alongside genuine semantic change.  
    
% \section*{Acknowledgments}

% Custom bibliography entries only
\bibliography{references}

\appendix

    \begin{table*}
        \section{Corpus Dimensions: Country-Level Communities}
        \label{app:corpus_dimensions-country}
        \footnotesize
        \centering
        \begin{tabular}{l rr rr rr rr}
            \toprule
            \multirow{2}{*}{Community} & \multicolumn{2}{c}{rpost} & \multicolumn{2}{c}{rstitle} & \multicolumn{2}{c}{rstext} & \multicolumn{2}{c}{rcomm} \\
            \cmidrule(lr){2-3} \cmidrule(lr){4-5} \cmidrule(lr){6-7} \cmidrule(lr){8-9}
            & $n$ & TTR & $n$ & TTR & $n$ & TTR & $n$ & TTR \\
            \midrule
            r/canada        & 441,965 & 0.097 & 174,600 & 0.109 & 30,678  & 0.029 & 18,461,782 & 0.010 \\
            r/usa           & 137,208 & 0.143 & 22,872  & 0.207 & 3,131   & 0.085 & 102,781    & 0.031 \\
            r/ireland       & 247,498 & 0.110 & 234,968 & 0.120 & 77,478  & 0.024 & 10,550,629 & 0.015 \\
            r/unitedkingdom & 363,259 & 0.101 & 146,188 & 0.114 & 21,951  & 0.033 & 7,381,335  & 0.011 \\
            r/australia     & 390,341 & 0.102 & 197,969 & 0.121 & 39,351  & 0.029 & 12,937,852 & 0.013 \\
            r/newzealand    & 161,387 & 0.124 & 136,330 & 0.130 & 50,483  & 0.027 & 8,781,356  & 0.015 \\
            r/Kenya         & 16,911  & 0.214 & 24,352  & 0.235 & 12,164  & 0.057 & 475,592    & 0.042 \\
            r/southafrica   & 81,221  & 0.156 & 56,548  & 0.169 & 18,796  & 0.041 & 1,563,293  & 0.022 \\
            r/india         & 971,301 & 0.092 & 480,930 & 0.097 & 114,554 & 0.023 & 12,454,839 & 0.017 \\
            r/pakistan      & 143,366 & 0.141 & 86,625  & 0.148 & 24,409  & 0.041 & 2,393,973  & 0.022 \\
            r/malaysia      & 119,919 & 0.141 & 73,520  & 0.156 & 18,546  & 0.040 & 3,457,047  & 0.025 \\
            r/Philippines   & 335,025 & 0.126 & 331,219 & 0.134 & 89,933  & 0.031 & 13,678,914 & 0.026 \\
            \bottomrule
        \end{tabular}
        \caption{Corpus dimensions ($n$ and TTR) of Inner Circle and Outer Circle country-level Reddit communities across posts (\texttt{rpost}), titles (\texttt{rstitle}), body text (\texttt{rstext}), and comments (\texttt{rcomm}).}
        \label{tab:reddit_communities}
    \end{table*}
    
    \begin{table*}
        \section{Corpus Dimensions: New Zealand-related Communities}
        \label{app:corpus_dimensions-nz}
        \footnotesize
        \centering
        \begin{tabular}{l rr rr rr rr}
            \toprule
            \multirow{2}{*}{Community} & \multicolumn{2}{c}{rpost} & \multicolumn{2}{c}{rstitle} & \multicolumn{2}{c}{rstext} & \multicolumn{2}{c}{rcomm} \\
            \cmidrule(lr){2-3} \cmidrule(lr){4-5} \cmidrule(lr){6-7} \cmidrule(lr){8-9}
            & $n$ & TTR & $n$ & TTR & $n$ & TTR & $n$ & TTR \\
            \midrule
            r/Aleague              & 40,540  & 0.157 & 23,078  & 0.169 & 13,950 & 0.046 & 1,544,712  & 0.030 \\
            r/allblacks            & 1,258   & 0.329 & 808     & 0.404 & 663    & 0.138 & 28,140     & 0.057 \\
            r/antarctica           & 3,111   & 0.263 & 3,775   & 0.298 & 2,487  & 0.078 & 46,819     & 0.044 \\
            r/auckland             & 24,673  & 0.166 & 66,252  & 0.178 & 43,759 & 0.031 & 2,127,594  & 0.024 \\
            r/aucklandeats         & 464     & 0.445 & 3,216   & 0.360 & 3,113  & 0.074 & 66,001     & 0.065 \\
            r/AveragePicsOfNZ      & 5,780   & 0.298 & 959     & 0.483 & 519    & 0.399 & 37,467     & 0.117 \\
            r/CasualNZ             & 1,069   & 0.469 & 2,735   & 0.103 & 2,559  & 0.079 & 129,274    & 0.044 \\
            r/chch                 & 6,672   & 0.234 & 19,629  & 0.258 & 14,469 & 0.051 & 423,332    & 0.035 \\
            r/ConservativeKiwi     & 19,788  & 0.194 & 11,555  & 0.233 & 8,309  & 0.053 & 723,197    & 0.026 \\
            r/Coronavirus\_NZ      & 6,738   & 0.201 & 2,321   & 0.310 & 889    & 0.108 & 118,740    & 0.033 \\
            r/diynz                & 3,851   & 0.182 & 13,177  & 0.255 & 10,970 & 0.038 & 204,011    & 0.031 \\
            r/DownUnderTV          & 569     & 0.272 & 8,452   & 0.311 & 6,061  & 0.153 & 43,043     & 0.085 \\
            r/dunedin              & 1,827   & 0.342 & 6,626   & 0.310 & 3,606  & 0.083 & 73,625     & 0.049 \\
            r/ImagesOfNewZealand   & 21,392  & 0.185 & 9       & 0.780 & 3      & 0.596 & 23,439     & 0.036 \\
            r/LegalAdviceNZ        & 266     & 0.360 & 10,472  & 0.213 & 10,038 & 0.022 & 167,432    & 0.019 \\
            r/MapsWithoutNZ        & 16,994  & 0.202 & 3,512   & 0.298 & 585    & 0.311 & 109,616    & 0.094 \\
            r/newzealand           & 188,212 & 0.121 & 199,674 & 0.127 & 98,576 & 0.022 & 12,065,075 & 0.014 \\
            r/NewZealandWildlife   & 3,799   & 0.261 & 2,279   & 0.359 & 1,837  & 0.131 & 59,456     & 0.074 \\
            r/NZBitcoin            & 1,183   & 0.270 & 4,037   & 0.202 & 1,273  & 0.096 & 33,084     & 0.045 \\
            r/NZcarfix             & 107     & 0.523 & 1,584   & 0.374 & 1,558  & 0.082 & 33,239     & 0.052 \\
            r/nzev                 & 1,323   & 0.307 & 2,027   & 0.353 & 1,855  & 0.078 & 62,340     & 0.041 \\
            r/nzgardening          & 1,074   & 0.275 & 3,518   & 0.332 & 3,369  & 0.071 & 48,537     & 0.054 \\
            r/nzgonewild           & 79,683  & 0.140 & 27,404  & 0.170 & 166    & 0.380 & 471,200    & 0.084 \\
            r/NZhookups            & 14,510  & 0.156 & 44,854  & 0.131 & 15,610 & 0.069 & 92,228     & 0.056 \\
            r/nzpolitics           & 2,571   & 0.259 & 1,511   & 0.352 & 1,312  & 0.082 & 67,320     & 0.035 \\
            r/NZTrees              & 8,949   & 0.181 & 12,326  & 0.236 & 6,288  & 0.068 & 173,552    & 0.043 \\
            r/PartyParrot          & 30,653  & 0.200 & 7,519   & 0.272 & 940    & 0.158 & 292,062    & 0.054 \\
            r/PersonalFinanceNZ    & 3,759   & 0.201 & 35,185  & 0.170 & 25,208 & 0.022 & 811,741    & 0.019 \\
            r/sheep                & 3,898   & 0.269 & 2,879   & 0.322 & 2,250  & 0.059 & 31,533     & 0.055 \\
            r/Tauranga             & 571     & 0.418 & 1,880   & 0.427 & 1,517  & 0.120 & 35,581     & 0.065 \\
            r/thetron              & 1,715   & 0.337 & 4,748   & 0.351 & 3,685  & 0.088 & 85,831     & 0.053 \\
            r/universityofauckland & 1,819   & 0.244 & 25,582  & 0.235 & 18,612 & 0.029 & 183,589    & 0.026 \\
            r/Wellington           & 20,681  & 0.121 & 50,925  & 0.155 & 30,443 & 0.035 & 1,224,800  & 0.027 \\
            \bottomrule
        \end{tabular}
        \caption{Corpus dimensions ($n$ and TTR) of New Zealand-related Reddit communities across posts (\texttt{rpost}), titles (\texttt{rstitle}), body text (\texttt{rstext}), and comments (\texttt{rcomm}).}
        \label{tab:nz_communities}
    \end{table*}

    \begin{table*}
        \section{Distribution of Features}
        \label{app:features}
        \footnotesize
        \centering
        \begin{tabular}{lll cccccc}
            \toprule
            Suffix & Source & Target & NZ & AU & UK & IE & US & CA \\
            \midrule
            \multirow{26}{*}{-ie/-y}
            & brownie   & slice              & 592   & 586   & 231 & 397   & 1,059 & 1 \\
            & chippy    & potato\_chip       & 121   & 112   & 334 & 140   & 11    & - \\
            & cocky     & cockatoo           & 90    & 297   & 42  & 68    & 86    & - \\
            & cuzzy     & cousin             & 131   & 21    & 1   & 1     & -     & - \\
            & durrie    & cigarette          & 44    & 109   & -   & -     & -     & - \\
            & fizzy     & soda               & 326   & 98    & 115 & 220   & 19    & - \\
            & greenie   & environmentalist   & 285   & 1,114 & 18  & 13    & 37    & - \\
            & kindy     & kindergarten       & 740   & 416   & -   & 4     & 1     & - \\
            & lippy     & lipstick           & 4     & 3     & 2   & -     & -     & - \\
            & mozzie    & mosquito           & 48    & 293   & 4   & 10    & -     & 1 \\
            & nappy     & diaper             & 16    & 25    & 10  & 18    & -     & - \\
            & pokie     & poker              & 396   & 2,474 & 9   & 7     & 8     & - \\
            & pommy     & brit               & 42    & 312   & 11  & 9     & -     & - \\
            & scarfie   & university\_otago  & 92    & 1     & -   & -     & -     & - \\
            & scratchie & lotto              & 70    & 71    & 1   & 6     & 1     & - \\
            & sharpie   & bird               & 167   & 144   & 58  & 109   & 248   & 1 \\
            & sparky    & electrician        & 1,039 & 1,210 & 112 & 119   & 178   & 1 \\
            & stubbie   & beer               & 23    & 234   & 1   & 1     & 3     & - \\
            & tinnie    & marijuana          & 293   & 272   & 4   & 6     & 4     & - \\
            & townie    & city               & 126   & 49    & 60  & 318   & 106   & - \\
            & trackie   & pants              & 11    & 105   & 29  & 101   & 1     & - \\
            & tradie    & tradesman          & 1,814 & 3,745 & 5   & 34    & 18    & - \\
            & truckie   & driver             & 140   & 481   & -   & 6     & 2     & - \\
            & vollie    & volunteer          & 2     & 37    & -   & -     & -     & - \\
            & welly     & wellington         & 58    & 1     & 1   & 4     & -     & - \\
            & westie    & auckland           & 107   & 151   & 13  & 54    & 8     & - \\
            \midrule
            \multirow{10}{*}{-o}
            & aggro     & angry              & 186   & 237   & 168 & 248   & 45    & - \\
            & agro      & angry              & 141   & 584   & 72  & 182   & 118   & - \\
            & arvo      & afternoon          & 950   & 1,766 & 6   & 11    & 3     & - \\
            & bizzo     & business           & 19    & 21    & -   & 2     & -     & - \\
            & hospo     & hospitality        & 3,369 & 1,289 & 2   & 12    & 3     & - \\
            & kiddo     & child              & 579   & 557   & 228 & 651   & 1,476 & 5 \\
            & rego      & registration       & 3,265 & 4,950 & 9   & 19    & 5     & - \\
            & righto    & okay               & 644   & 1,954 & 306 & 91    & 89    & 2 \\
            & servo     & petrol\_station    & 287   & 3,326 & 11  & 11    & 10    & 1 \\
            & smoko     & break              & 650   & 1,534 & 1   & 16    & 8     & 1 \\
            \midrule
            \multirow{19}{*}{-er}
            & banger    & sausage            & 549   & 574   & 319 & 1,227 & 380   & 3 \\
            & bludger   & unemployed         & 505   & 2,508 & 6   & 5     & 2     & - \\
            & bottler   & good               & 18    & 25    & 21  & 59    & 31    & 1 \\
            & cobbler   & sheep              & 45    & 61    & 30  & 73    & 52    & 1 \\
            & damper    & bread              & 158   & 419   & 73  & 85    & 385   & 1 \\
            & dunger    & car                & 65    & 5     & 1   & -     & 2     & - \\
            & flatter   & roommate           & 149   & 158   & 85  & 94    & 184   & - \\
            & joker     & man                & 448   & 708   & 307 & 640   & 592   & 7 \\
            & offsider  & rugby              & 29    & 117   & 1   & -     & -     & - \\
            & packer    & insulation         & 171   & 2,109 & 56  & 48    & 79    & - \\
            & rager     & party              & 65    & 69    & 11  & 49    & 86    & - \\
            & rigger    & beer               & 92    & 74    & 12  & 8     & 98    & - \\
            & slipper   & spank              & 39    & 2,517 & 54  & 128   & 51    & - \\
            & sneaker   & shoes              & 79    & 62    & 11  & 35    & 74    & - \\
            & snapper   & fish               & 1,291 & 234   & 23  & 486   & 70    & - \\
            & spinner   & coin               & 207   & 395   & 210 & 248   & 70    & - \\
            & swagger   & traveller          & 66    & 88    & 77  & 108   & 107   & - \\
            & tramper   & hiker              & 181   & -     & 3   & -     & 1     & - \\
            & trundler  & trolley            & 92    & 8     & 1   & 2     & -     & - \\
            \midrule
            \multirow{4}{*}{-s}
            & maccas    & mcdonalds          & 2,771 & 9,180 & 16  & 23    & 22    & - \\
            & togs      & swimming           & 601   & 435   & 22  & 112   & 6     & - \\
            & turps     & paint              & 104   & 186   & 5   & 7     & -     & - \\
            & wellies   & gumboot            & 98    & 18    & 208 & 694   & 9     & - \\
            \bottomrule
        \end{tabular}
        \caption{Raw token counts across \texttt{r/newzealand} (NZ), \texttt{r/australia} (AU), \texttt{r/unitedkingdom} (UK), \texttt{r/ireland} (IE), \texttt{r/usa} (US), and \texttt{r/canada} (CA) for the 59 hypocoristic source--target pairs grouped by morphological ending.}
        \label{tab:hypocoristic_counts}
    \end{table*}

    \begin{figure*}
      \centering
        \section{Visualising Semantic Shift}
        \label{app:semantic_shift}
        \begin{subfigure}[t]{0.75\textwidth}
            \centering
            \includegraphics[width=\textwidth]{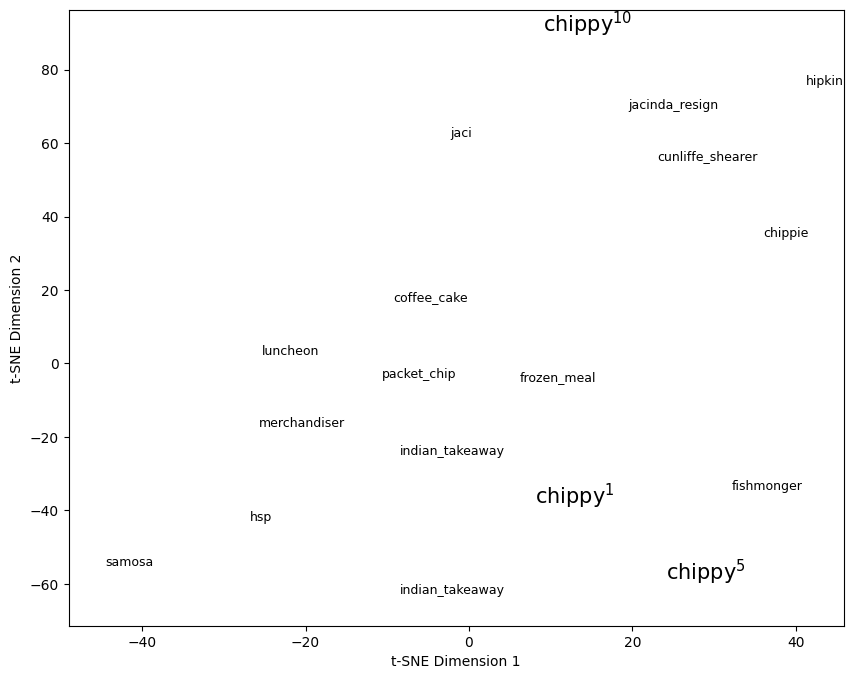}
            \subcaption{\texttt{chippy}}
        \end{subfigure}
        \begin{subfigure}[t]{0.75\textwidth}
            \centering
            \includegraphics[width=\textwidth]{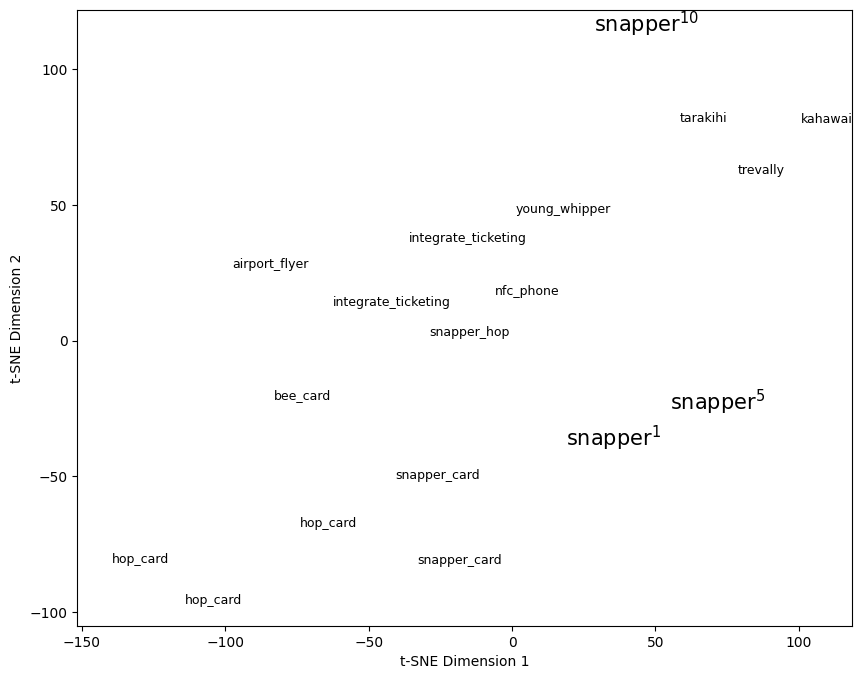}
            \subcaption{\texttt{snapper}}
        \end{subfigure}
        
      \vspace{6pt}
      \caption{Semantic Shift of \textit{chippy} and \textit{snapper}. Semantic shift of \textit{chippy} over three periods: chippy\textsuperscript{1} (before 2016-11), chippy\textsuperscript{5} (2021-07 to 2022-01), and chippy\textsuperscript{10} (after 2024-06). Semantic shift of \textit{snapper} over three periods: snapper\textsuperscript{1} (before 2016-11), snapper\textsuperscript{5} (2021-07 to 2022-01), and snapper\textsuperscript{10} (after 2024-06).}
      \label{fig:hypocoristics_tsne}
      
    \end{figure*}

    \begin{table*}
        \section{Cosine Similarity in Transformer-based Models}
        \label{app:llm}
        \footnotesize
        \centering
        \begin{tabular}{ll cc cc cc cc c}
            \toprule
            \multirow{2}{*}{Source} & \multirow{2}{*}{Target} & \multicolumn{2}{c}{BERT} & \multicolumn{2}{c}{RoBERTa} & \multicolumn{2}{c}{XLM-RoBERTa} & \multicolumn{2}{c}{GPT-2} & \multirow{2}{*}{Google300} \\
            \cmidrule(lr){3-4} \cmidrule(lr){5-6} \cmidrule(lr){7-8} \cmidrule(lr){9-10}
            & & Base & Large & Base & Large & Base & Large & Base & Large & \\
            \midrule
            bach    & crib         & 0.375 & 0.149 & 0.838 & 0.971 & 0.979 & 0.984 & -     & -     & 0.107 \\
            banger  & sausage      & 0.334 & 0.413 & 0.887 & 0.977 & 0.982 & 0.950 & 0.965 & 0.317 & 0.211 \\
            beehive & government   & 0.212 & 0.385 & 0.829 & 0.960 & 0.962 & 0.956 & -     & -     & 0.056 \\
            bog     & toilet       & 0.733 & 0.804 & 0.904 & 0.975 & 0.987 & 0.987 & 0.993 & 0.306 & 0.179 \\
            dairy   & superette    & 0.395 & 0.413 & 0.851 & 0.966 & 0.974 & 0.983 & 0.981 & 0.195 & 0.256 \\
            fizzy   & soda         & 0.369 & 0.499 & 0.936 & 0.981 & 0.990 & 0.976 & 0.981 & 0.534 & 0.432 \\
            raro    & cordial      & 0.369 & 0.129 & 0.875 & 0.978 & 0.992 & 0.989 & 0.984 & 0.313 & -     \\
            snag    & sausage      & 0.291 & 0.503 & 0.890 & 0.973 & 0.992 & 0.947 & 0.971 & 0.299 & 0.063 \\
            tramp   & hike         & 0.244 & 0.172 & 0.891 & 0.976 & 0.980 & 0.971 & 0.987 & 0.375 & 0.150 \\
            yarn    & conversation & 0.730 & 0.892 & 0.832 & 0.936 & 0.987 & 0.995 & 0.995 & 0.249 & 0.086 \\
            \bottomrule
        \end{tabular}
        \caption{Cosine similarity scores across BERT \citep{devlin_bert_2019}, RoBERTa \citep{liuRoBERTaRobustlyOptimized2019}, XLM-RoBERTa, GPT-2 \citep{vaswaniAttentionAllYou2017}, and Google300 \citep{mikolov_efficient_2013} for NZE lexical pairs.}
        \label{tab:model_scores}
    \end{table*}

\end{document}